\documentclass[letterpaper]{article} 
\usepackage{aaai2027}  
\nocopyright
\usepackage[hyphens]{url}  
\usepackage{graphicx} 
\usepackage{natbib}  
\usepackage{caption} 

\usepackage{xcolor}

\usepackage{algorithm}
\usepackage{algorithmic}

\usepackage{booktabs}

\usepackage{amsmath}
\usepackage{amssymb}

\usepackage{xspace}

\newcommand{\method}{SLEA\xspace}
\newcommand{\Method}{SLEA\xspace}

\newcommand{\vx}{\mathbf{x}}       
\newcommand{\vv}{\mathbf{v}}       
\newcommand{\mW}{\mathbf{W}}       
\newcommand{\vh}{\mathbf{h}}       
\newcommand{\vr}{\mathbf{r}}       

\newcommand{\langs}{\Lambda}       
\newcommand{\cJ}{\mathcal{J}}      
\newcommand{\cP}{\mathcal{P}}      
\newcommand{\cN}{\mathcal{N}}      

\newcommand{\vk}{\mathbf{k}}       
\newcommand{\mK}{\mathbf{K}}       
\newcommand{\mKlang}{\mathbf{H}} 
\newcommand{\mC}{\mathbf{C}}       
\newcommand{\mM}{\mathbf{M}}       
\newcommand{\mG}{\mathbf{G}}       
\newcommand{\mR}{\mathbf{R}}       
\newcommand{\vb}{\mathbf{b}}       
\newcommand{\vone}{\mathbf{1}}     
\newcommand{\vzero}{\mathbf{0}}    
\newcommand{\vkstar}{\mathbf{k}^\star}  
\newcommand{\vd}{\mathbf{d}}       
\newcommand{\vcstar}{\mathbf{c}^\star}  
\newcommand{\vzstar}{\mathbf{v}^\star}  
\newcommand{\vdelta}{\delta}       

\newcommand{\Amin}{A_{\min}}       
\newcommand{\tauweak}{\tau_{\mathrm{weak}}}   
\newcommand{\taufire}{\tau_{\mathrm{fire}}}   

\newcommand{\bzero}{\ensuremath{\text{EN-Key}}\xspace}  
\newcommand{\bone}{\ensuremath{\text{PL-Key}}\xspace}   

\newcommand{\eff}{\ensuremath{\mathrm{eff}}\xspace}   
\newcommand{\gen}{\ensuremath{\mathrm{gen}}\xspace}   
\newcommand{\locn}{\ensuremath{\mathrm{loc}}\xspace}  
\newcommand{\locho}{\ensuremath{\mathrm{loc}_{\mathrm{ho}}}\xspace} 

\newcommand{\ie}{i.e.,\xspace}

\title{SLEA: Shared Locality-Preserving Editing for All Languages}

\author{
    Xiang Liu\textsuperscript{\rm 1},
    Changjiang Gao\textsuperscript{\rm 1,\rm 2},
    Ruoxi Zhou\textsuperscript{\rm 1},
    Shujian Huang\textsuperscript{\rm 1}\corresponding
}
\affiliations{
    \textsuperscript{\rm 1}National Key Laboratory for Novel Software Technology, Nanjing University, China\\
    \textsuperscript{\rm 2}Department of Linguistics and Translation, City University of Hong Kong, China\\
    \{liuxiang, gaocj, rx\_zhou\}@smail.nju.edu.cn, huangsj@nju.edu.cn
}

\begin{document}
\raggedbottom

\maketitle

\begin{abstract}
Multilingual knowledge editing faces an efficacy--locality tradeoff that many prior methods move along rather than push forward: either to edit in every target language for higher language-wise efficacy, costing multiple writes and perturbing unrelated knowledge more (lower locality); or to edit only in one language (often English) for higher locality, but having weaker efficacy in other target languages. In this paper, we propose SLEA (Shared Locality-Preserving Editing for All Languages), which pushes this Pareto frontier forward with one shared key--value target per fact, using: (1) a shared key constructed by a max--min quadratic program over language-specific firing scores; (2) a shared target value fitted across target languages using negative log-likelihood and KL-divergence losses; and (3) zero-residual neighbor-subject protection constraints at selected positions in neighboring prompts to reduce leakage. Across four base models (sized $7$--$14$B) on Multi-CounterFact, SLEA improves locality over the compared write controls. On Qwen3-8B, this advantage persists across all four tested edit scales and is particularly pronounced after a thousand-fact edit. On BMIKE-53, SLEA also generalizes beyond the five languages used to construct its edits, achieving mean efficacy of $0.806$ across 46 languages excluded from editing. We further examine the association's key and value behavior, finding that a covariance-weighted firing score tracks residual-coefficient magnitudes in joint edits and that SAE features reveal stronger English identity in shared-key outputs but stronger non-English identity at language-specific keys.
\end{abstract}

\begin{links}
    \link{Code}{https://github.com/NJUNLP/SLEA}
\end{links}

\section{Introduction}
\label{sec:intro}

Knowledge editing (KE) aims to update factual information stored in a trained model and has become an active research area for large language models (LLMs). A prominent line of work on transformer-based LLMs \citep{vaswani2017attention}, including ROME \citep{meng2022locating} and MEMIT \citep{meng2023mass}, treats multilayer perceptron (MLP) layers as key--value associative memories \citep{geva2020transformer}. For example, given the prompt \emph{``The Eiffel Tower is located in''}, the hidden representation of \emph{``Eiffel Tower''} serves as a key that activates an associated value and helps the model produce \emph{``Paris''}. For a target fact, ROME maps its key to a new value $v'$, while MEMIT extends this approach to editing thousands of facts at once \citep{yao2023knowledge}. As more key--value pairs are written into the same weights, interference among their keys becomes a potential scaling bottleneck.

A multilingual edit should take effect across its target languages, yet cross-lingual transfer is uneven \citep{wang2024crosslingual}. The same fact may be represented differently across languages \citep{ifergan2025beneath}, making it difficult to achieve both efficacy (the edit takes effect across target languages) and locality (unrelated knowledge remains unchanged). We compare two complete key--value write schemes: EN-Key/Value fits one English association using English targets, whereas PL-Key/Value fits one association independently for each target language. At smaller edit scales, PL-Key/Value achieves higher efficacy than EN-Key/Value, but uses $|\langs|$ writes per fact and has lower locality. At larger scales, it also loses its efficacy advantage; EN-Key/Value retains one write per fact and higher locality.

Some multilingual editing methods retain separate language-specific edits and manage their interactions \citep{sun2025mitigating,lee2026merging} (Section~\ref{sec:related}). Rather than managing conflicts among separate writes, we seek to account for language-specific representations when constructing the edit itself: to improve efficacy in each target language, avoid interference among writes for the same fact, and reduce leakage to unrelated inputs. This raises three challenges: constructing a shared key that responds across target languages, fitting a shared value that elicits the desired answers, and limiting leakage to neighboring knowledge.

\begin{figure*}[t]
\centering
\includegraphics[width=1.0\textwidth]{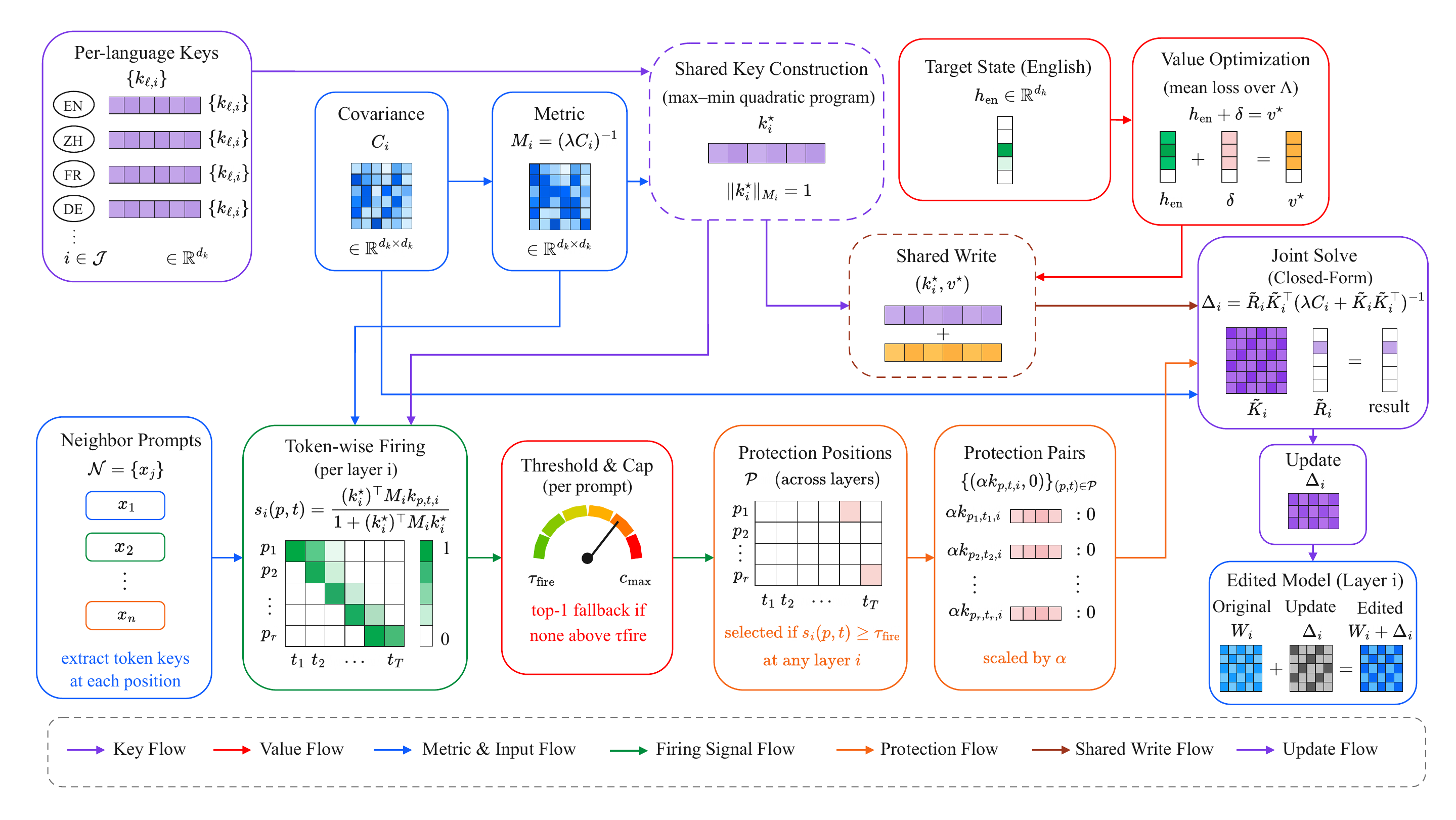}
\caption{\textbf{\Method overview.} Per-language keys are fused by a max--min quadratic program (QP) into a shared key $\vkstar_i$ at each edited layer; this key also scores neighboring prompts to select zero-target neighbor-subject protection pairs. Together with the target fitted across languages $\vzstar$, the shared key and protection pairs enter a joint least-squares update at that layer.}
\label{fig:overview}
\end{figure*}

Here, we propose \Method (Shared Locality-Preserving Editing for All Languages) to address these challenges. For key generation, we aggregate per-language keys into one shared key $\vkstar$ in two steps: solving a max--min quadratic program using MEMIT's inverse second-moment metric that \textbf{maximizes the weakest single-pair influence score (\emph{firing}) among target languages} to determine its direction, and setting its norm in closed form. We then optimize a shared target value by gradient descent \textbf{using negative log-likelihood (NLL) and KL divergence losses averaged over languages}. For neighbor-subject protection, \Method \textbf{adds zero-target protection columns at selected positions in neighboring prompts}, imposing a soft penalty on observed leakage around neighbor subjects.

This design has three main strengths:
\begin{itemize}

\item \textbf{A shared target association.} For each fact, SLEA optimizes one $(\vkstar,\vzstar)$ target across the target languages. Its number of nonzero edit targets therefore stays at one as languages are added, avoiding the growing number of per-language writes and interference among their keys.

\item \textbf{Neighbor-subject protection.} Zero-target protection columns are placed at selected positions in neighboring prompts, and we measure locality on neighbor positions that were not directly pinned during editing.

\item \textbf{A controllable trade-off.} Adjusting the number and strength of protection constraints yields measured efficacy--locality operating points.
\end{itemize}

\section{Related Work}
\label{sec:related}

\paragraph{Knowledge editing.}
Transformer feed-forward layers have been modeled as key--value memories \citep{geva2020transformer,geva2021transformer}; knowledge-neuron analyses also localize factual representations in these layers \citep{dai2022knowledge}. ROME applies a rank-one weight update \citep{meng2022locating}; MEMIT distributes covariance-aware edits across layers \citep{meng2023mass}, while localization does not always predict edit success \citep{hase2023does}. Other work learns edit updates \citep{mitchell2022fast}, applies in-context edits \citep{zheng2023context}, and studies multi-hop transfer \citep{zhong2023mquake}.

REP \citep{yan2025keys} analyzes locate-and-edit weight updates using whitened key similarity and derives worst-case robustness criteria over semantically equivalent keys. It addresses monolingual paraphrases by training a gated adapter with a contrastive objective. In contrast, \Method uses a worst-language criterion over existing per-language keys to construct a shared key for permanent weight editing, without a trained adapter. SUIT \citep{park2025suit}, MEMIT-Merge \citep{dong2025memitmerge}, and ORE \citep{yu2026orthogonal} address key subspaces and conflicts among batch edits.

\paragraph{Multilingual knowledge editing.}
Cross-lingual factual consistency motivates dedicated multilingual editing methods and benchmarks \citep{qi2023crosslingual,wang2024crosslingual,beniwal2024crosslingual,green2025abeledits,durrani2025editing}. Using single-language edits as probes, prior work finds that cross-lingual answer consistency does not necessarily entail shared factual representations, particularly across scripts \citep{ifergan2025beneath}. LU-LAFNs identifies language-agnostic factual neurons and caches neuron-value updates for injection when the edited subject matches at inference time \citep{zhang2024factual}. MEMAT supplements a single-language MEMIT edit with learned attention-head corrections for cross-lingual transfer \citep{tamayo2024memat}. LangEdit uses null-space projection to isolate sequential language-specific updates \citep{sun2025mitigating}; model-merging approaches reconcile independently edited models \citep{lee2026merging}. X-KDE uses cross-lingual instruction tuning and target-language preference optimization for knowledge synchronization \citep{wu2025editonce}. \Method instead optimizes one shared nonzero key--value target per fact for permanent MLP weight editing.

\paragraph{Locality preservation.}
Locality-oriented editors constrain weight changes \citep{decao2021editing}, store edits in an explicit memory \citep{mitchell2022memory}, or use a discrete key--value codebook or parametric side memory \citep{hartvigsen2023aging,wang2024wise}. MEMIT's covariance term de-emphasizes directions associated with unedited keys \citep{meng2023mass}. AlphaEdit constrains updates to a covariance near-null subspace \citep{fang2025alphaedit}. \Method's neighbor-subject protection selects token positions in neighboring prompts using the firing score and adds zero-target columns to the joint solve, yielding a soft, data-dependent penalty.
\section{Preliminaries}
\label{sec:prelim}

\paragraph{Language models as associative memories.}
A transformer computes $P(x_t \mid x_{<t})$ through stacked layers, each combining attention with an MLP. The MLP can be viewed as a key--value associative memory \citep{geva2020transformer,geva2021transformer}: at the last subject token, the down-projection input acts as a key $\vk$ and the MLP output as the associated value $\vv$. For a model operating in the target languages $\langs$, the same fact induces one key per language, $\vk_{l,i}$ for language $l$ at layer $i$.

\paragraph{Problem formulation.}
A fact is a subject--relation--object triple $(s, r, o)$---e.g., (\emph{Eiffel Tower}, \emph{located in}, \emph{Paris})---expressed by parallel edit prompts about the subject $s$ in the languages $\langs$; a counterfactual edit replaces the original object $o^{\mathrm{true}}$ with a new object $o^{\mathrm{new}}$. Given a batch of $N$ facts, a multilingual editing method rewrites MLP weights at layers $\cJ$ to favor $o^{\mathrm{new}}$ over $o^{\mathrm{true}}$ on edit prompts in the target languages (efficacy, $\eff$) and on their paraphrases (generalization, $\gen$), while limiting changes on neighborhood prompts $\cN$ (locality, $\locn$). Section~\ref{sec:exp:setup} defines these metrics and their aggregation over facts and languages. We compare two complete key--value write schemes: EN-Key/Value pairs one English key with a value fitted only on English targets ($N$ pairs), while PL-Key/Value pairs each language-specific key with a value fitted independently for that language ($|\langs|N$ pairs).

\paragraph{The MEMIT baseline solve.}
MEMIT \citep{meng2023mass} computes an update $\Delta_i$ to the MLP down-projection weight $\mW_i$ at each edit layer $i\in\cJ$ using a regularized least-squares solve. For $T_i$ sampled down-projection inputs $\mathbf{x}_{i,\tau}\in\mathbb{R}^{d}$, the regularization matrix is their uncentered second moment:
\[
\mC_i=\frac{1}{T_i}\sum_{\tau=1}^{T_i}
\mathbf{x}_{i,\tau}\mathbf{x}_{i,\tau}^{\top}.
\]
Let $\mK_i$ stack the edit keys as columns and $\mR_i$ stack their corresponding layerwise target residuals. The solve yields the following update:
\begin{equation}
\Delta_i=\mR_i\mK_i^\top
\bigl(\lambda\mC_i+\mK_i\mK_i^\top\bigr)^{-1}.
\label{eq:memit}
\end{equation}
Here $\lambda$ weights the second-moment penalty. At each layer, the residuals are recomputed against the current outputs and divided by the number of remaining edit layers. We use the following inverse metric:
\begin{equation}
\mM_i=(\lambda\mC_i)^{-1}.
\label{eq:metric}
\end{equation}
For each language $l$ and layer $i$, we form $\vk_{l,i}$ by equally averaging the key at the last subject token of the original edit prompt and the mean key from five sampled context prompts. \Method uses the same solver: its firing score follows from the single-pair solve (Section~\ref{sec:key}), and neighbor-subject protection adds zero-residual columns (Section~\ref{sec:preserve}).
\section{Method}
\label{sec:method}

\Method (Figure~\ref{fig:overview}) constructs one shared nonzero edit target per fact from a shared key $\vkstar$ (Section~\ref{sec:key}) and a shared target value $\vzstar$ (Section~\ref{sec:value}). Neighbor-subject protection adds zero-residual pairs to the joint solve (Section~\ref{sec:preserve}).

\subsection{Shared Key}
\label{sec:key}

We first quantify how a write at key $\vk$ affects a prompt represented by key $\vk'$. For a single written key $\vk$, the MEMIT solve \eqref{eq:memit} gives the following residual coefficient at a query key $\vk'$:
\begin{equation}
s(\vk,\vk')=
\frac{\vk^\top\mM_i\vk'}{1+\vk^\top\mM_i\vk}.
\label{eq:firing}
\end{equation}
For a single pair with residual $\vr$, applying the Sherman--Morrison identity to Eq.~\eqref{eq:memit} gives $\Delta_i\vk'=\vr\,s(\vk,\vk')$. We use this exact single-pair coefficient as the \emph{firing} score for shared-key construction and neighbor selection in the joint batch.

For a fact, stack its per-language keys $\{\vk_{l,i}\}_{l\in\langs}$ as rows of $\mKlang_i\in\mathbb{R}^{|\langs|\times d}$, distinct from the edit-key columns of $\mK_i$ in Eq.~\eqref{eq:memit}. We choose a shared-key direction $\vd$ to maximize the weakest language's single-pair firing. With $a_l=\vd^\top\mM_i\vk_{l,i}$ and $\vd^\top\mM_i\vd=1$, Eq.~\eqref{eq:firing} gives $s(\vd,\vk_{l,i})=a_l/2$. The max--min problem is therefore
$\max_{\vd:\,\vd^\top\mM_i\vd=1}\min_{l\in\langs}a_l$.

When $\mM_i\succ0$ and the language-key rows have full rank, a direction with all $a_l>0$ exists. We can therefore minimize the $\mM_i$-norm of a direction subject to $a_l\geq1$ for every language, then normalize the result. The minimum-norm direction lies in the span of the language keys: writing $\vd=\mKlang_i^\top\mathbf{c}$ and $\vb=\mG_i\mathbf{c}\ge\vone$ gives the quadratic program (QP):
\begin{equation}
\min_{\vb\ge\vone}\ \vb^\top\mG_i^{-1}\vb,
\qquad
\mG_i=\mKlang_i\mM_i\mKlang_i^\top.
\label{eq:qp}
\end{equation}
If $\vb_i^\star$ solves Eq.~\eqref{eq:qp}, the shared direction is $\vd_i=\mKlang_i^\top\mG_i^{-1}\vb_i^\star$. The active constraints identify the languages attaining the minimum firing. We set the key's norm in closed form:
\begin{equation}
\vkstar_i=
\frac{\vd_i}{\sqrt{\vd_i^\top\mM_i\vd_i}}.
\label{eq:norm}
\end{equation}
This unit-$\mM_i$-norm scaling maximizes the worst-language single-pair firing along the chosen direction.

Let $s_{l,t}$ be the firing score for language $l$ at the $t$-th edit layer in application order. We combine these scores using MEMIT's remaining-residual allocation:
\begin{equation}
A_l=1-\prod_{t=1}^{|\cJ|}
\left(1-\frac{s_{l,t}}{|\cJ|-t+1}\right).
\label{eq:combined}
\end{equation}
The derivations of the single-pair coefficient and the QP are given in Appendix~\ref{app:derivations}. We use $\Amin=\min_{l\in\langs}A_l$ as the pre-edit worst-language cross-layer score.

\subsection{Shared Target Value}
\label{sec:value}

At an edited layer $i$, a language key can be written as
$\vk_{l,i}=\vkstar_i+\boldsymbol{\epsilon}_{l,i}$.
For these fixed input keys, their MLP outputs under the updated weight differ by
$(\mW_i+\Delta_i)\boldsymbol{\epsilon}_{l,i}$.
We fit one shared target value across the target languages:
\begin{equation}
\begin{aligned}
&\vzstar=\vh_{\mathrm{en}}+\vdelta,\\
&\vdelta\in
\arg\min_{\|\delta\|\leq4\|\vh_{\mathrm{en}}\|}
\mathcal{L}_{\mathrm{val}}(\delta),\\
\mathcal{L}_{\mathrm{val}}(\delta)
&=\frac{1}{|\langs|}\sum_{l\in\langs}\mathrm{NLL}_l(\delta)\\
&\quad+\frac{\lambda_{\mathrm{KL}}}{|\langs|}
\sum_{l\in\langs}\mathrm{KL}_l(\delta)
+\mu\,\frac{\|\delta\|}{\|\vh_{\mathrm{en}}\|^2}.
\end{aligned}
\label{eq:value}
\end{equation}
Here $\vh_{\mathrm{en}}$ is the pre-edit English hidden state at the value layer $z$. Each $\mathrm{NLL}_l$ averages the new target's token losses, while the reverse-KL term anchors language $l$'s predictive distribution to its pre-edit state. Following \citet{meng2022locating}, we use $\lambda_{\mathrm{KL}}=0.0625$ and $\mu=10^{-3}$. The language losses receive equal weight; Appendix~\ref{app:valuesep} compares alternative objectives. We approximately optimize the objective once per fact with Adam, rescaling $\vdelta$ after an update if its norm exceeds $4\|\vh_{\mathrm{en}}\|$.

\subsection{Neighbor-Subject Protection}
\label{sec:preserve}

The diagnostic in Appendix~\ref{app:leakpos} shows elevated firing near neighboring subjects. A shared key may also respond to related inputs, allowing the edit to affect neighboring facts. We therefore score valid token positions in each fact's neighboring prompts $\cN$ and select positions for protection:
\begin{equation}
\sigma_p(t)=\max_{i\in\cJ}
s(\vkstar_i,\vk_{p,t,i}),
\qquad
\cP=\bigcup_{p\in\cN}\{(p,t):t\in T_p\}.
\label{eq:preserve_select}
\end{equation}
Here $\vk_{p,t,i}$ is the query key at token $t$ of neighbor prompt $p$. For each prompt, $T_p$ contains up to $c_{\max}=8$ positions with the largest signed scores satisfying $\sigma_p(t)\ge\taufire=0.05$. If none reaches the threshold, we select its highest-scoring valid position.

The selected neighbor keys enter the MEMIT solve alongside the edit keys, with zero target residuals:
\begin{equation}
\begin{aligned}
\Delta_i
&=\tilde{\mR}_i\tilde{\mK}_i^\top
\bigl(\lambda\mC_i+
\tilde{\mK}_i\tilde{\mK}_i^\top\bigr)^{-1},\\
\tilde{\mK}_i
&=[\mK_{\mathrm{edit},i},\ \alpha\mK_{\cP,i}],\\
\tilde{\mR}_i
&=[\bar{\mR}_i,\ \vzero].
\end{aligned}
\label{eq:preserve}
\end{equation}
For the $t$-th edited layer $i$,
$\bar{\mR}_i=
(\mathbf{V}^{\star}-\mathbf{Z}_{z,i}^{\mathrm{current}})
/(|\cJ|-t+1)$.
Here $\mathbf{V}^{\star}$ stacks the per-fact targets, and
$\mathbf{Z}_{z,i}^{\mathrm{current}}$ stacks the current value-layer outputs on the English edit prompts after preceding layer updates. Both the shared edit keys and neighbor-token keys are captured from the unedited model and held fixed across layerwise solves.

The zero-residual columns impose a soft penalty on changes along selected neighbor-key directions. We use $\alpha=1.0$ in the default configuration and vary it in the protection-strength analysis (Section~\ref{sec:exp:frontier}). We also evaluate a $32$-pin greedy selector that balances firing against $M$-cosine redundancy and a $10$-pin QP-fused selector that merges corresponding neighbor keys across languages (Section~\ref{sec:exp:main}).

\begin{algorithm}[t]
\caption{\Method batch edit}
\label{alg:training}
\begin{algorithmic}[1]
\REQUIRE Pre-edit model, multilingual requests, neighbors $\cN$
\REQUIRE Edit layers $\cJ$ and second moments $\{\mC_i\}$
\STATE Fit one $\vzstar$ per fact using \eqref{eq:value}
\STATE Capture language and neighbor-token keys from the pre-edit model
\STATE Compute $\mM_i=(\lambda\mC_i)^{-1}$ for each $i\in\cJ$
\FOR{each fact and edit layer $i\in\cJ$}
    \STATE Solve \eqref{eq:qp} and normalize $\vkstar_i$ using \eqref{eq:norm}
\ENDFOR
\STATE Select each fact's $\cP$ using \eqref{eq:firing} and \eqref{eq:preserve_select}
\FOR{each edit layer $i\in\cJ$ in application order}
    \STATE Read current value-layer outputs on English edit prompts
    \STATE Form $\bar{\mR}_i$ using the remaining-layer allocation
    \STATE Solve \eqref{eq:preserve} jointly over all edit and protection columns; apply $\Delta_i$
\ENDFOR
\end{algorithmic}
\end{algorithm}

\section{Experiments}
\label{sec:experiments}

\subsection{Experimental Setup}
\label{sec:exp:setup}

\paragraph{Dataset and evaluation.} We evaluate multilingual edits on Multi-CounterFact \citep{jiang2026clicker}, which extends CounterFact \citep{meng2022locating} to $\langs=\{\mathrm{en},\mathrm{zh},\mathrm{fr},\mathrm{ja},\mathrm{de}\}$. Its English facts were translated with GPT-4o-mini using deterministic decoding and checked by back-translation and native-speaker verification on the Chinese and Japanese subsets. Each fact supplies an edit prompt, paraphrase prompts, a new-versus-true object pair, and ten neighboring prompts per language. For the primary Qwen3-8B-Base comparison \citep{qwen3}, we use nested fact sets of $n\in\{50,200,500,1000\}$; methods compared at a given scale edit the same facts.

All evaluation prompts use the language-specific two-shot Q\&A format without chain-of-thought. Efficacy ($\eff$) is the fraction of edit prompts for which the new object's total log-likelihood exceeds that of the true object. Generalization ($\gen$) applies the same criterion to paraphrased edit prompts. Locality ($\locn$) is the fraction of neighboring prompts whose greedy next-token prediction is unchanged by the edit. Scores are averaged over facts and languages. In the original-neighborhood protocol, protection positions are selected from the neighborhood pool on which locality is measured. A separate split-neighborhood protocol selects protection positions from the first five of ten neighboring prompts per fact and language and measures unpinned locality ($\locho$) on positions from the remaining five.

\paragraph{Methods and implementation.} EN-Key/Value writes one English key paired with a value fitted only on English targets per fact. PL-Key/Value writes one key and an independently fitted value for each target language. Both controls are unprotected in Table~\ref{tab:main}, where their edit keys are recomputed at each edited layer after preceding updates. Their protected configurations in Table~\ref{tab:ablation} use keys captured before editing. SLEA also captures its edit and protection keys before editing and holds them fixed across the layerwise solves. We compare an AlphaEdit-style per-language method \citep{fang2025alphaedit}, averaged updates from independently edited models \citep{ilharco2023editing,lee2026merging}, and a LangEdit-style adaptation \citep{sun2025mitigating}. Section~\ref{sec:exp:ablation} examines the three write schemes with and without neighbor-subject protection. Appendix~\ref{app:key-only} reports a separate key-only ablation using multilingual value fitting for both controls.

On Qwen3-8B-Base, all methods edit MLP down-projection layers $\cJ=\{7,\ldots,11\}$, with target layer $z=11$. The per-layer uncentered second moment $\mC_i$ is estimated from $100{,}000$ sampled English Wikipedia documents; the default MEMIT weight is $\lambda=15000$. We approximately optimize the shared value offset $\vdelta$ with Adam at learning rate $0.5$ for at most $25$ steps, rescaling it when necessary to satisfy $\|\vdelta\|\leq4\|\vh_{\mathrm{en}}\|$. Neighbor-subject protection uses the single-pair firing surrogate $s(\cdot)\geq\taufire=0.05$, a cap of eight selected tokens per prompt, and default strength $\alpha=1$. The solve uses float64 and the model runs in bfloat16. Further implementation details are provided in Appendix~\ref{app:implementation}. Each reported result comes from one run; at $n=200$, two additional context-template draws changed mean efficacy and locality by at most $0.005$ relative to the main run.

\subsection{Editing at Scale}
\label{sec:exp:main}
\label{sec:exp:frontier}

Table~\ref{tab:main} shows that SLEA maintains locality as the edit batch grows: its locality remains at least $0.830$ from $n=50$ to $n=1000$, while EN-Key/Value drops from $0.893$ to $0.520$ and PL-Key/Value from $0.714$ to $0.140$. SLEA's locality margins over these two complete key--value controls grow from $0.015$ and $0.194$ at $n=50$ to $0.310$ and $0.690$ at $n=1000$. At larger edit scales, SLEA also exceeds both controls in efficacy, so these widening locality margins establish a stronger efficacy--locality advantage.

\begin{table*}[t]
\centering
\resizebox{\textwidth}{!}{%
\begin{tabular}{lccc@{\hspace{7pt}}ccc@{\hspace{7pt}}ccc@{\hspace{7pt}}ccc}
\toprule
& \multicolumn{3}{c}{$n=50$}
& \multicolumn{3}{c}{$n=200$}
& \multicolumn{3}{c}{$n=500$}
& \multicolumn{3}{c}{$n=1000$}\\
\cmidrule(r{7pt}){2-4}
\cmidrule(r{7pt}){5-7}
\cmidrule(r{7pt}){8-10}
\cmidrule{11-13}
Method
& \eff & \gen & \locn
& \eff & \gen & \locn
& \eff & \gen & \locn
& \eff & \gen & \locn\\
\midrule
EN-Key/Value ($N$)
& 0.808 & 0.798 & 0.893
& 0.791 & 0.789 & 0.774
& 0.818 & 0.809 & 0.645
& 0.801 & 0.785 & 0.520\\
PL-Key/Value ($|\langs|N$)
& 0.972 & 0.972 & 0.714
& \textbf{0.983} & 0.981 & 0.581
& 0.646 & 0.642 & 0.092
& 0.685 & 0.677 & 0.140\\
\Method
& 0.972 & 0.974 & \textbf{0.908}
& 0.965 & 0.957 & \textbf{0.865}
& 0.916 & 0.894 & \textbf{0.836}
& 0.806 & 0.777 & \textbf{0.830}\\
\midrule
\Method\ w/ fused protection ($10$ pins)
& 0.976 & 0.976 & 0.854
& 0.982 & \textbf{0.983} & 0.734
& \textbf{0.975} & \textbf{0.968} & 0.632
& \textbf{0.967} & \textbf{0.954} & 0.542\\
\Method\ w/ greedy protection ($32$ pins)
& 0.976 & 0.976 & 0.889
& 0.973 & 0.974 & 0.803
& 0.960 & 0.949 & 0.752
& 0.930 & 0.910 & 0.712\\
\midrule
\multicolumn{13}{l}{\emph{Competing methods}}\\
AlphaEdit-style
& \textbf{0.992} & \textbf{0.990} & 0.457
& 0.930 & 0.928 & 0.259
& 0.517 & 0.513 & 0.000
& 0.491 & 0.492 & 0.000\\
Merging ($5$-model avg)
& 0.956 & 0.952 & 0.764
& 0.964 & 0.962 & 0.660
& 0.948 & 0.941 & 0.539
& 0.928 & 0.915 & 0.443\\
LangEdit-style
& 0.980 & 0.976 & 0.708
& 0.973 & \textbf{0.983} & 0.502
& 0.933 & 0.928 & 0.313
& 0.696 & 0.688 & 0.125\\
\bottomrule
\end{tabular}%
}
\caption{Five-language Qwen3-8B-Base results on nested fact sets. EN-Key/Value uses an English key and an English-only fitted value; PL-Key/Value uses language-specific keys and independently fitted values. Both controls are unprotected. Fused and greedy SLEA variants use smaller sets of selected protection positions. AlphaEdit-style denotes the per-language variant; LangEdit-style uses sequential null-space updates with multilingual value fitting. Bold denotes the highest reported value in each metric column; ties are both marked.}
\label{tab:main}
\end{table*}

At $n=1000$, the default protection setting achieves the highest locality among SLEA's configurations, while lighter protection recovers efficacy. At $n\geq500$, greedy protection exceeds every non-SLEA method in Table~\ref{tab:main} on both efficacy and locality. Fused protection favors efficacy, whereas greedy protection retains more locality; together with the default configuration, they provide operating points across the efficacy--locality trade-off.

\begin{figure}[t]
\centering
\includegraphics[width=\columnwidth]{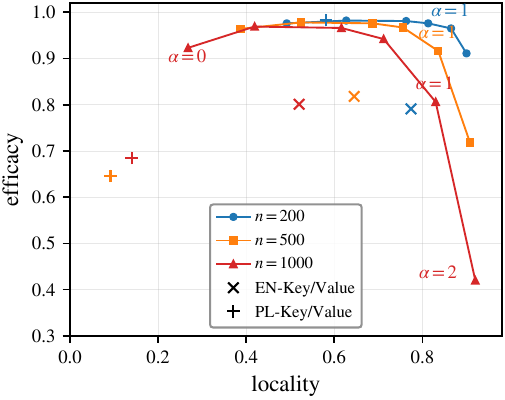}
\caption{Efficacy--locality operating points as SLEA's protection strength $\alpha$ varies. Curves show results at $n=200,500,1000$; at each scale, crosses and plus signs mark the unprotected EN-Key/Value and PL-Key/Value controls, respectively.}
\label{fig:alpha_frontier}
\end{figure}

Figure~\ref{fig:alpha_frontier} shows how protection strength $\alpha$ changes SLEA's efficacy--locality balance. Across the tested scales, the sweep offers a favorable efficacy--locality balance relative to both unprotected key--value controls. At the larger scales, it includes operating points that exceed both controls in efficacy and locality. Additional sensitivity to the second-moment weight $\lambda$ is reported in Appendix~\ref{app:lambda}.

Additional sensitivity to the second-moment weight $\lambda$ is reported in Appendix~\ref{app:lambda}.

\subsection{Association and Neighbor-Subject Protection}
\label{sec:exp:ablation}
\label{sec:exp:additional}

We examine how the shared key--value association and neighbor-subject protection shape the efficacy--locality balance. Table~\ref{tab:ablation} compares the three complete write schemes with and without protection at $n=200$ and $n=1000$. The protected configurations have higher locality for every scheme at both scales. For SLEA, locality rises from $0.492$ to $0.865$ at $n=200$ and from $0.268$ to $0.830$ at $n=1000$. With protection, SLEA achieves substantially higher efficacy than EN-Key/Value at similar locality. It also achieves higher locality than PL-Key/Value, with the gap widening from $0.036$ to $0.420$ as the edit batch grows. These comparisons show how protection preserves locality while the shared key--value association supports multilingual efficacy with one nonzero association per fact.

\begin{table*}[t]
\centering
{\small
\begin{tabular}{lccc@{\hspace{12pt}}ccc}
\toprule
& \multicolumn{3}{c}{Without protection}
& \multicolumn{3}{c}{With protection}\\
\cmidrule(r{12pt}){2-4}\cmidrule{5-7}
Method & \eff & \gen & \locn & \eff & \gen & \locn\\
\midrule
\multicolumn{7}{l}{\emph{$n=200$}}\\
\Method
& 0.976 & 0.977 & 0.492
& 0.965 & 0.957 & 0.865\\
EN-Key/Value
& 0.791 & 0.789 & 0.774
& 0.747 & 0.739 & 0.898\\
PL-Key/Value
& 0.983 & 0.981 & 0.581
& 0.973 & 0.968 & 0.829\\
\midrule
\multicolumn{7}{l}{\emph{$n=1000$}}\\
\Method
& 0.923 & 0.910 & 0.268
& 0.806 & 0.777 & 0.830\\
EN-Key/Value
& 0.801 & 0.785 & 0.520
& 0.671 & 0.650 & 0.837\\
PL-Key/Value
& 0.685 & 0.677 & 0.140
& 0.862 & 0.844 & 0.410\\
\bottomrule
\end{tabular}}
\caption{Complete key--value write schemes with and without neighbor-subject protection at $n=200$ and $n=1000$. All configurations use the same original-neighborhood evaluation protocol.}
\label{tab:ablation}
\end{table*}

We next evaluate whether SLEA preserves predictions on neighboring prompts that contribute no protection positions. In this split-neighborhood experiment, the first five of ten neighboring prompts per fact and language supply candidate protection positions; the remaining five are used to measure unpinned locality ($\locho$). Table~\ref{tab:unpinned} compares SLEA with protected and unprotected EN-Key/Value and PL-Key/Value controls under this protocol. SLEA has higher efficacy and unpinned locality than protected PL-Key/Value at every tested scale. Protected EN-Key/Value attains higher unpinned locality, while SLEA achieves substantially higher efficacy. At $n=1000$, their efficacy/unpinned-locality pairs are $0.916/0.731$ and $0.725/0.767$, respectively. These results show that SLEA retains multilingual efficacy while preserving neighboring predictions on positions excluded from protection selection.

\begin{table*}[t]
\centering
\resizebox{\textwidth}{!}{%
\begin{tabular}{lccc@{\hspace{7pt}}ccc@{\hspace{7pt}}ccc@{\hspace{7pt}}ccc}
\toprule
& \multicolumn{3}{c}{$n=50$}
& \multicolumn{3}{c}{$n=200$}
& \multicolumn{3}{c}{$n=500$}
& \multicolumn{3}{c}{$n=1000$}\\
\cmidrule(r{7pt}){2-4}
\cmidrule(r{7pt}){5-7}
\cmidrule(r{7pt}){8-10}
\cmidrule{11-13}
Method
& \eff & \gen & \locho
& \eff & \gen & \locho
& \eff & \gen & \locho
& \eff & \gen & \locho\\
\midrule
\Method
& \textbf{0.976} & \textbf{0.976} & 0.871
& 0.976 & 0.976 & 0.790
& \textbf{0.956} & \textbf{0.946} & 0.759
& \textbf{0.916} & \textbf{0.893} & 0.731\\
EN-Key/Value w/ protection
& 0.804 & 0.798 & \textbf{0.907}
& 0.762 & 0.753 & \textbf{0.869}
& 0.760 & 0.745 & \textbf{0.804}
& 0.725 & 0.705 & \textbf{0.767}\\
PL-Key/Value w/ protection
& 0.960 & 0.974 & 0.843
& 0.974 & 0.976 & 0.761
& 0.931 & 0.919 & 0.586
& 0.815 & 0.805 & 0.313\\
EN-Key/Value w/o protection
& 0.808 & 0.798 & 0.892
& 0.791 & 0.789 & 0.772
& 0.818 & 0.809 & 0.644
& 0.801 & 0.785 & 0.508\\
PL-Key/Value w/o protection
& 0.972 & 0.972 & 0.713
& \textbf{0.983} & \textbf{0.981} & 0.563
& 0.646 & 0.642 & 0.081
& 0.685 & 0.677 & 0.121\\
\bottomrule
\end{tabular}%
}
\caption{Split-neighborhood comparison of complete key--value write schemes. Protected configurations select positions from the first five neighboring prompts per fact and language; unpinned locality ($\locho$) is evaluated on positions from the remaining five. Unprotected configurations use the same evaluation positions. Bold denotes the highest value in each metric column.}
\label{tab:unpinned}
\end{table*}

\subsection{Shared-Key and Firing Diagnostics}
\label{sec:exp:firing-batch}

\paragraph{Shared-key behavior.} In the five-language Qwen3-8B setting, the shared key remains close in direction to the mean of the per-language keys, with mean cosine $0.93\pm0.07$. The max--min objective shapes the shared key to increase the weakest single-pair firing score. Across the tested models, the pre-edit worst-language score $\Amin$ helps diagnose shared-key efficacy: Mistral-7B \citep{jiang2023mistral} has the lowest mean score ($0.602$) and also shows lower SLEA efficacy than the Qwen models.

\paragraph{Firing in joint edits.} Equation~\eqref{eq:firing} scores how strongly a written key affects a query key in a single-pair solve. In a joint solve, the corresponding coefficient measures how strongly an edit residual contributes at that query key after accounting for all edit and protection keys. We compare the two quantities at $n=50,200,1000$ and find Pearson correlations of $0.990$, $0.974$, and $0.952$, respectively. These results show that the covariance-weighted firing score used to construct SLEA's shared key tracks residual-coefficient magnitudes in the resulting joint edits.

\subsection{Shared-Value and Language Representations}
\label{sec:exp:sae}

\paragraph{Shared-value geometry.} The optimized shared target is fairly stable under an anchor change: using a Chinese rather than English anchor gives targets with mean cosine $0.959$. The fitted offset is also fact-specific; a rank-$20$ decomposition across facts explains only $21\%$ of its variance.

\paragraph{Value-side language features.} We examine how the edit is expressed using a Qwen-Scope sparse autoencoder \citep{deng2026qwenscope} (SAE; TopK $k=100$, width $65{,}536$) on the post-layer-$11$ residual stream. For $n=200$ facts, we construct two post-layer states at each language's subject position, holding the residual context and edited MLP weights fixed: one uses the MLP output at the language-specific key, and the other uses the output at the shared key. Monolingual Wikipedia sentences provide a language-specificity score for each SAE feature. Non-English language-identity features are stronger at their respective language keys, while English-identity features are stronger in the shared-key output. These profiles give the constructed shared association a concrete feature-level interpretation: one fitted factual target is expressed with different language-identity signatures depending on the key. Together with SLEA's multilingual efficacy, this connects its one-association design to how the edit is realized across languages.

\subsection{Language Coverage and Cost}
\label{sec:exp:coverage-limits}
\label{sec:exp:cost-sensitivity}

\paragraph{Other models and benchmarks.} The locality pattern extends beyond Qwen3-8B. At $n=200$, SLEA obtains efficacy/locality $0.962/0.874$ on Qwen2.5-7B \citep{qwen25}, compared with $0.797/0.787$ for EN-Key/Value and $0.977/0.561$ for PL-Key/Value. On Qwen3-14B, the corresponding results are $0.964/0.911$, $0.777/0.854$, and $0.973/0.637$. Mistral-7B \citep{jiang2023mistral} shows a different efficacy outcome: SLEA reaches $0.675/0.852$, below EN-Key/Value and PL-Key/Value in efficacy ($0.773$ and $0.922$) but above them in locality ($0.556$ and $0.270$). Its weaker cross-language key alignment is consistent with lower shared-key efficacy. On five-language MLaKE \citep{wei2025mlake}, SLEA obtains $0.982/0.881$, compared with $0.791/0.648$ for EN-Key/Value and $0.987/0.404$ for PL-Key/Value. Across these models and benchmarks, SLEA achieves higher locality than both complete key--value controls; on the Qwen models and MLaKE, it also exceeds EN-Key/Value in efficacy. Additional cross-model results with the key-only controls are reported in Appendix~\ref{app:crossmodel}.

\paragraph{Broader language coverage.} We evaluate a 51-language subset of BMIKE-53 CounterFact \citep{nie2025bmike} with complete coverage for the selected facts at $n=200$, applying permanent MLP weight edits. An English key with a value fitted only on English targets obtains efficacy/generalization/locality of $0.669/0.669/0.746$. Fitting the English-key value across all 51 languages gives $0.852/0.843/0.325$. SLEA's shared key--value association with neighbor-subject protection obtains $0.807/0.789/0.759$. Its lowest per-language efficacy is $0.575$ in Tamil, and its lowest locality is $0.520$ in Portuguese. SLEA thus exceeds the English-only control on all three metrics and achieves much higher locality than the English-key control fitted across all 51 languages.

\paragraph{Generalization beyond edit languages.} We next test whether an association constructed from five languages transfers to languages excluded from editing. On the same $n=200$ BMIKE-53 facts, SLEA-5 uses only English, Chinese, French, Japanese, and German to construct its shared key, fit its value, and select protection positions. On the remaining 46 languages, it achieves efficacy/generalization/locality of $0.806/0.802/0.708$. Evaluated on those same 46 languages, SLEA-51, which includes them during editing, obtains $0.801/0.784/0.747$; the English-only control obtains $0.660/0.662/0.742$. SLEA-5 exceeds the English-only control in efficacy and generalization in every one of the 46 languages. These results show that the shared association generalizes beyond the languages used to construct it.

\paragraph{Runtime and memory.} In a separate matched profile, we compare SLEA with unprotected EN-Key/Value using the same prepared assets, hardware, and measurement boundaries. Times cover the full run, including editing, evaluation, and weight restoration; memory is peak PyTorch GPU allocation. At $n=200$, SLEA takes $841.5$\,s and reaches $40.5$\,GB, compared with $1140.2$\,s and $22.5$\,GB for EN-Key/Value. At $n=1000$, SLEA takes $4526.2$\,s versus $5591.1$\,s and reaches $94.3$\,GB versus $22.7$\,GB. SLEA finishes faster in this profile while using more peak memory.
\section{Conclusion}
\label{sec:conclusion}

In this work, we propose \Method, which constructs one shared key--value association per fact for multilingual knowledge editing. A max--min quadratic program shapes the shared key to respond to language-specific representations, while the shared value is fitted across languages to elicit their desired answers. Together, the shared key and value form one nonzero edit target per fact, avoiding separate writes for each target language. Neighbor-subject protection adds zero-residual columns at selected positions in neighboring prompts to limit leakage.

To guide key construction and protection placement, we use a firing score derived from the single-pair MEMIT solve. Across the measured edit scales, this score strongly tracks residual-coefficient magnitudes in joint solves (Pearson $r=0.952$--$0.990$), connecting our key-construction criterion to the realized batch update. The split-neighborhood results show that SLEA preserves neighboring predictions on prompts excluded from protection selection. The ablations show complementary roles: the shared association supports multilingual efficacy, while neighbor-subject protection improves locality across write schemes. An SAE analysis of Qwen3-8B post-layer residual states finds stronger English-identity features in shared-key outputs and stronger non-English identity at the corresponding per-language keys. Together, these results characterize cross-lingual key firing and the language-asymmetric value-side representations revealed by a shared edit.

Overall, varying protection strength yields a controllable efficacy--locality frontier. As edit batches grow, SLEA sustains multilingual efficacy through its shared association while protection preserves substantially more neighboring knowledge than the write-scheme baselines, making its efficacy--locality advantage increasingly pronounced. The BMIKE-53 results show that this one-association design supports cross-lingual generalization beyond the languages used during editing. The locality gains across models and benchmarks further demonstrate the value of this design at scale.

\section*{Acknowledgments}
We would like to thank the anonymous reviewers for their insightful comments. Shujian Huang is the corresponding author. This work is supported by National Natural Science Foundation of China (No. 62376116), the Fundamental Research Funds for the Central Universities (No. 2024300507), Fundamental and Interdisciplinary Disciplines Breakthrough Plan of the Ministry of Education of China (No. JYB2025XDXM118).

\bibliography{refs}

\clearpage
\appendix
\section{Derivations}
\label{app:derivations}

\subsection{Exact Single-Pair Firing}
\label{app:firing}

We derive the firing coefficient \eqref{eq:firing} used throughout
Section~\ref{sec:method}. For a batch consisting of a single pair
$(\vk, \vr)$, the baseline solve \eqref{eq:memit} reduces to the rank-one
update $\Delta_i=\vr\,\vk^\top(\lambda\mC_i+\vk\vk^\top)^{-1}$, so the
post-edit output at a prompt whose key is $\vk'$ shifts by
$\Delta_i\vk'=\vr\cdot\vk^\top(\lambda\mC_i+\vk\vk^\top)^{-1}\vk'$.
Sherman--Morrison on $\lambda\mC_i+\vk\vk^\top$ gives, with
$\mM_i=(\lambda\mC_i)^{-1}$ \eqref{eq:metric},

\begin{equation}
(\lambda\mC_i+\vk\vk^\top)^{-1}
=\mM_i-\frac{\mM_i\vk\vk^\top\mM_i}{1+\vk^\top\mM_i\vk},
\label{eq:sm}
\end{equation}

and therefore

\begin{equation}
\begin{aligned}
\vk^\top(\lambda\mC_i+\vk\vk^\top)^{-1}\vk'
&=\vk^\top\mM_i\vk'
-\frac{(\vk^\top\mM_i\vk)\,(\vk^\top\mM_i\vk')}{1+\vk^\top\mM_i\vk}\\
&=\frac{\vk^\top\mM_i\vk'}{1+\vk^\top\mM_i\vk}
=s(\vk,\vk').
\end{aligned}
\label{eq:firingderiv}
\end{equation}

The residual delivered to $\vk'$ is thus exactly $\vr\,s(\vk,\vk')$: firing
is the signed coefficient of the written residual that a prompt receives, exact for a
single written pair. In the multi-pair joint solve \eqref{eq:memit} the
inverse couples all written keys, so $s(\cdot,\cdot)$ is the single-pair
influence we adopt as the design criterion for the QP \eqref{eq:qp} and the
protection set \eqref{eq:preserve_select}, not an exact account of the joint
solve.

\subsection{Derivation of the Max--Min Firing QP}
\label{app:qpdual}

We derive the equivalent QP \eqref{eq:qp} of the main text and the equalization
property used in Section~\ref{sec:key}. The max-min problem over direction
$\vd$ at layer $i$ is
\[
\max_{\vd:\vd^\top\mM_i\vd=1}\ \min_{l\in\langs}\ a_l,
\qquad a_l=\vd^\top\mM_i\vk_{l,i}.
\]
Under the unit-norm constraint the firing
$s_{l,i}=a_l/(1+\vd^\top\mM_i\vd)=a_l/2$, so maximizing the minimum numerator
maximizes the minimum firing.

\paragraph{Whitening and span reduction.}
With $\mathbf{u}=\mM_i^{1/2}\vd$ and $\mathbf{p}_l=\mM_i^{1/2}\vk_{l,i}$ the
problem is $\max_{\|\mathbf{u}\|=1}\min_l \mathbf{u}^\top\mathbf{p}_l$. Any
component of $\mathbf{u}$ orthogonal to $\mathrm{span}\{\mathbf{p}_l\}$ leaves
every $\mathbf{u}^\top\mathbf{p}_l$ unchanged while consuming norm, so the
optimum lies in the span: $\mathbf{u}=\sum_l c_l\mathbf{p}_l$, i.e.,
$\vd=\mKlang_i^\top\mathbf{c}$.

\paragraph{Equivalent QP.}
With $\vd=\mKlang_i^\top\mathbf{c}$, the numerators are $\mathbf{a}=\mG_i\mathbf{c}$
and the constraint is $\mathbf{c}^\top\mG_i\mathbf{c}=1$, with
$\mG_i=\mKlang_i\mM_i\mKlang_i^\top$ positive definite for keys in general position
($\mM_i\succ0$ and $\mKlang_i$ has full row rank). Writing $t=\min_l(\mG_i\mathbf{c})_l$, the optimum
solves $\min\ \mathbf{c}^\top\mG_i\mathbf{c}$ subject to
$(\mG_i\mathbf{c})_l\ge t$; substituting $\vb=\mG_i\mathbf{c}/t\ge\vone$, so
$\mathbf{c}=t\,\mG_i^{-1}\vb$ and
$\mathbf{c}^\top\mG_i\mathbf{c}=t^2\,\vb^\top\mG_i^{-1}\vb$, gives the equivalent
QP
\[
\min_{\vb\ge\vone}\ \vb^\top\mG_i^{-1}\vb.
\]
Unit-norm recovery yields $q^\ast=(\vb^\ast)^\top\mG_i^{-1}\vb^\ast$,
$t=1/\sqrt{q^\ast}$, $\vcstar_i=\mG_i^{-1}\vb^\ast/\sqrt{q^\ast}$, and
$\vkstar_i=\mKlang_i^\top\vcstar_i$. In the five-language experiments, the equivalent QP is solved
by enumerating the $2^{|\langs|}$ active sets of the bound $\vb\ge\vone$; no
iterative solver is involved.

\paragraph{Equalization.}
Since $\mathbf{a}=t\,\vb^\ast$, language $l$ has numerator
$a_l=t\,\vb^\ast_l\ge t$ and firing $a_l/2$, with equality exactly on the active constraints
$\vb^\ast_l=1$. Every minimal-firing language is thus active and shares the
same firing: the active constraints attain a common minimum.

\section{Additional Experimental Results}
\label{app:results}

\subsection{Key-Only Write-Scheme Ablation}
\label{app:key-only}

The main text compares complete key--value associations: EN-Key/Value fits its value only on English targets, and PL-Key/Value fits a separate value for each language. Here we isolate key selection while retaining a multilingual fitted value. We denote the earlier English-key/multilingual-value control by \bzero and the per-language-key/multilingual-value control by \bone. In \bzero, one English key is paired with the value fitted across all five languages. In \bone, each language key is paired with its own pre-edit value-layer state plus the same fitted multilingual offset. These are distinct from EN-Key/Value and PL-Key/Value in the main text. Both unprotected controls recompute their edit keys after preceding layer updates; the protected variants capture their edit and protection keys before editing.

\begin{table*}[!t]
\centering
\resizebox{\textwidth}{!}{%
\begin{tabular}{lccc@{\hspace{7pt}}ccc@{\hspace{7pt}}ccc@{\hspace{7pt}}ccc}
\toprule
& \multicolumn{3}{c}{$n=50$} & \multicolumn{3}{c}{$n=200$}
& \multicolumn{3}{c}{$n=500$} & \multicolumn{3}{c}{$n=1000$}\\
\cmidrule(r{7pt}){2-4}\cmidrule(r{7pt}){5-7}\cmidrule(r{7pt}){8-10}\cmidrule{11-13}
Method & \eff & \gen & \locn & \eff & \gen & \locn
& \eff & \gen & \locn & \eff & \gen & \locn\\
\midrule
$\bzero$ ($N$)
& 0.916 & 0.910 & 0.838 & 0.897 & 0.900 & 0.710
& 0.910 & 0.908 & 0.546 & 0.897 & 0.887 & 0.325\\
$\bone$ ($|\langs|N$)
& 0.988 & 0.996 & 0.737 & 0.987 & 0.991 & 0.571
& 0.596 & 0.611 & 0.053 & 0.634 & 0.625 & 0.073\\
\Method\ (Table~\ref{tab:main})
& 0.972 & 0.974 & 0.908 & 0.965 & 0.957 & 0.865
& 0.916 & 0.894 & 0.836 & 0.806 & 0.777 & 0.830\\
\bottomrule
\end{tabular}}
\caption{Key-only ablation on five-language Qwen3-8B-Base nested fact sets. \bzero and \bone use multilingual value fitting and no protection. The SLEA row repeats the main-text results solely to make the key-only comparison readable. The complete key--value controls appear in Table~\ref{tab:main}.}
\label{tab:key-only-main}
\end{table*}

The key-only controls in Table~\ref{tab:key-only-main} differ from the complete-association controls in Table~\ref{tab:main} in their fitted values. For example, at $n=1000$ the English-key/multilingual-value control has $0.897/0.887/0.325$ in efficacy/generalization/locality, whereas EN-Key/Value has $0.801/0.785/0.520$. The key-only results show how the two key choices behave when the multilingual value-fitting scheme is held fixed.

\FloatBarrier

\subsection{Additional Protection Results}
\label{app:fullgrid}

\begin{table*}[!t]
\centering
{\scriptsize
\setlength{\tabcolsep}{3pt}
\begin{tabular}{lccc@{\hspace{6pt}}ccc@{\hspace{6pt}}ccc@{\hspace{6pt}}ccc}
\toprule
& \multicolumn{3}{c}{$n=50$} & \multicolumn{3}{c}{$n=200$} & \multicolumn{3}{c}{$n=500$} & \multicolumn{3}{c}{$n=1000$}\\
\cmidrule(r{8pt}){2-4}\cmidrule(r{8pt}){5-7}\cmidrule(r{8pt}){8-10}\cmidrule{11-13}
Method & \eff & \gen & \locn & \eff & \gen & \locn & \eff & \gen & \locn & \eff & \gen & \locn\\
\midrule
\Method w/o protection & 0.976 & 0.974 & 0.669 & 0.976 & 0.977 & 0.492 & 0.964 & 0.958 & 0.387 & 0.923 & 0.910 & 0.268\\
$\bone$ + protection & 0.984 & 0.986 & 0.848 & 0.983 & 0.985 & 0.750 & 0.953 & 0.948 & 0.604 & 0.906 & 0.896 & 0.382\\
$\bzero$ + protection & 0.916 & 0.900 & 0.914 & 0.869 & 0.870 & 0.873 & 0.854 & 0.840 & 0.830 & 0.806 & 0.784 & 0.805\\
\bottomrule
\end{tabular}}
\caption{Additional Qwen3-8B-Base protection results with the key-only controls defined in Appendix~\ref{app:key-only}. The protected \bzero and \bone rows use multilingual value fitting; they are distinct from the protected complete key--value controls in Table~\ref{tab:ablation}.}
\label{tab:genfull}
\end{table*}

\subsection{Key-Only Controls on Unpinned Neighbors}
\label{app:key-only-unpinned}

We also evaluated the earlier key-only controls under the split-neighborhood protocol of Section~\ref{sec:exp:ablation}. Protection positions are selected from the first five neighboring prompts per fact and language, and unpinned locality is measured on the remaining five. Table~\ref{tab:key-only-unpinned} keeps these results separate from the complete key--value comparison in Table~\ref{tab:unpinned}; its SLEA row repeats the matched split-neighborhood results.

\begin{table*}[!t]
\centering
\resizebox{\textwidth}{!}{%
\begin{tabular}{lccc@{\hspace{7pt}}ccc@{\hspace{7pt}}ccc@{\hspace{7pt}}ccc}
\toprule
& \multicolumn{3}{c}{$n=50$} & \multicolumn{3}{c}{$n=200$}
& \multicolumn{3}{c}{$n=500$} & \multicolumn{3}{c}{$n=1000$}\\
\cmidrule(r{7pt}){2-4}\cmidrule(r{7pt}){5-7}\cmidrule(r{7pt}){8-10}\cmidrule{11-13}
Method & \eff & \gen & \locho & \eff & \gen & \locho
& \eff & \gen & \locho & \eff & \gen & \locho\\
\midrule
\Method & 0.976 & 0.976 & 0.871 & 0.976 & 0.976 & 0.790
& 0.956 & 0.946 & 0.759 & 0.916 & 0.893 & 0.731\\
$\bzero$ w/ protection & 0.916 & 0.900 & 0.885 & 0.885 & 0.885 & 0.815
& 0.881 & 0.868 & 0.760 & 0.848 & 0.834 & 0.711\\
$\bone$ w/ protection & 0.988 & 0.990 & 0.776 & 0.982 & 0.988 & 0.654
& 0.938 & 0.927 & 0.495 & 0.841 & 0.833 & 0.277\\
$\bzero$ w/o protection & 0.920 & 0.914 & 0.835 & 0.898 & 0.900 & 0.694
& 0.910 & 0.909 & 0.545 & 0.898 & 0.886 & 0.319\\
$\bone$ w/o protection & 0.988 & 0.996 & 0.738 & 0.987 & 0.990 & 0.559
& 0.602 & 0.606 & 0.057 & 0.635 & 0.626 & 0.066\\
\bottomrule
\end{tabular}}
\caption{Split-neighborhood results for the key-only controls with multilingual value fitting. The SLEA row is repeated from Table~\ref{tab:unpinned}; the comparison uses the same evaluation positions, but the key-only rows must not be confused with the complete-association controls in that table.}
\label{tab:key-only-unpinned}
\end{table*}

\FloatBarrier

\subsection{Neighbor-Token Firing Diagnostic}
\label{app:leakpos}

On 50 Qwen3-8B-Base facts, we measured the shared key's firing at
every token of four neighborhood prompts per language. Across edit
layers 7--11, the mean maximum absolute firing within identified
neighbor-subject spans was $0.028$--$0.055$, compared with a
prompt-wide mean of $0.008$--$0.020$. The subject spans were
identified heuristically for this diagnostic; the protection selector scores valid
positions throughout each neighboring prompt. A complementary analysis reports absolute firing of $0.03$--$0.06$ on neighbor subjects overall, $0.12$--$0.33$ for same-category neighbors, and $0.44$--$0.67$ for edit prompts. These measurements motivate selecting protection positions near neighboring subjects.

\subsection{Calibrated Efficacy Prediction}
\label{app:ceiling}

The QP key's calibrated predicted efficacy of $0.990$ is based on cached keys and
the metric $\mM$, with no additional model forward pass: per-layer joint-solve response coefficients for a candidate key are combined using the aggregation rule of Eq.~\eqref{eq:combined}, rather than the single-pair coefficients used in the main text and
mapped to realized efficacy by a logistic
$P=\sigma(7.819A-0.644)$ fit by maximum likelihood on 750 $(A, y)$ pairs from
three \emph{realized} key constructions (\bzero, a mean key, and a Euclidean
max-min key; 50 facts $\times$ $|\langs|$ languages each), which it predicts within
$0.02$ absolute. Applied to the QP key (mean $A$ $0.700$), the map predicts
$0.990$ per-language efficacy; the measured efficacy is $0.976$.
The QP key's norm is $0.801\times$ the mean natural key norm, \ie max-min firing is reached with
a key whose norm is slightly below the mean natural key norm.
The QP key is distinct from the three constructions used to fit the calibration.
Leave-one-construction-out validation (fit on two constructions, predict the third)
yields errors $<\!0.04$ across the three calibration constructions.

\FloatBarrier

\subsection{Cross-Model Replication}
\label{app:crossmodel}

The \bzero and \bone comparisons in this subsection use the earlier key-only controls with multilingual value fitting, as defined in Appendix~\ref{app:key-only}. The complete key--value controls for $n=200$ appear in the main text.

On Qwen2.5-7B-Base ($n{=}200$; edit layers $\{4,\dots,8\}$, target layer $z{=}8$, value-loss layer $27$, all chosen by the same localization procedure as for Qwen3-8B), the controls score \bzero $0.909/0.903/0.711$ and \bone $0.982/0.986/0.506$, while \method reaches $0.962/0.956/0.874$: locality $+0.368$ over \bone (Wilcoxon $p=1.4{\times}10^{-34}$, $200/200$ paired wins) and $+0.163$ over \bzero, with efficacy $+0.053$ over \bzero. Only $11/200$ facts fall below $\tauweak$ on this model; routing them to per-language keys changes efficacy by $-0.001$ while costing $0.016$ locality ($p=4.2{\times}10^{-9}$). At $n{=}500$, \method holds $0.924/0.845$ compared with $\bzero$ at locality $0.533$ and $\bone$ at efficacy/locality $0.524/0.007$; the locality margin is $+0.312$ (Wilcoxon $p=5.9{\times}10^{-83}$, $495/4/1$), while efficacy differences are not significant (McNemar $p=0.26$). At $n{=}1000$, \method holds $0.832/0.830$ while \bzero's locality drops to $0.334$ ($+0.496$, Wilcoxon $p=3.2{\times}10^{-165}$, $1000/0/0$) and \bone\ scores $0.489/0.002$ in efficacy/locality ($+0.828$ \locn, $p=2.8{\times}10^{-165}$, and $+0.343$ \eff); efficacy trails \bzero\ by $0.075$ (McNemar $p=7.8{\times}10^{-43}$), showing a similar efficacy--locality trade-off to Qwen3-8B.

Mistral-7B-v0.3 ($32$ layers; $n{=}200$; edit layers $\{4,\dots,8\}$, target layer $z{=}8$, value-loss layer $31$, same localization procedure) shows the largest locality margin among the four models: \method reaches \locn $0.852$ against \bzero's $0.515$ and \bone's $0.230$, a $+0.622$ margin over \bone (Wilcoxon $p=1.4{\times}10^{-34}$, $200/0/0$ paired) and $+0.337$ over \bzero ($p=2.1{\times}10^{-34}$), with the ordering \method\,$\gg$\,\bzero\,$\gg$\,\bone. Its efficacy ($0.675$) falls below both \bzero ($0.796$) and \bone ($0.887$) (McNemar vs.\ \bzero $b{=}59$, $c{=}180$, $p=2.0{\times}10^{-15}$; vs.\ \bone $p=1.2{\times}10^{-36}$). A geometric diagnostic is consistent with this result: Mistral's cross-lingual key cosine is $0.445$ (vs.\ $0.571$--$0.602$ on the Qwen models), and $151/200$ facts have $\Amin<\tauweak$ (mean $\Amin=0.602$, vs.\ $11/200$ such facts on Qwen2.5 and $47/200$ on Qwen3). The shared key consequently has lower worst-language firing than per-language keys on Mistral. Routing the geometrically weak facts to per-language keys attains efficacy $0.792$ versus $0.796$ for \bzero (McNemar $p=0.84$) and increases locality to $0.679$ ($+0.165$ over \bzero, $p{=}3.0{\times}10^{-34}$). Appendix~\ref{app:fallback} examines how routing scales on Qwen3. At $n{=}500$ the split persists at scale: \method holds \locn $0.803$ against \bzero's $0.349$ ($+0.454$, Wilcoxon $p=1.2{\times}10^{-83}$, $500/0/0$) and \bone's $0.114$ ($+0.689$, $p=1.2{\times}10^{-83}$), with efficacy $0.596$ still below both baselines ($0.792$/$0.818$), consistent with the geometric account.

Qwen3-14B-Base ($40$ layers; $n{=}200$; edit layers $\{9,\dots,13\}$, target $z{=}13$, value-loss layer $39$, same localization procedure) extends the comparison to a larger Qwen3 model. Cross-lingual key cosine is $0.602$ and mean $\Amin$ rises to $0.786$ (vs.\ $0.698$ on Qwen3-8B), so only $10/200$ facts are geometrically weak ($\Amin<\tauweak$), compared with $47/200$ on Qwen3-8B. \Method achieves dual-axis dominance over \bzero (\eff $0.964$ vs.\ $0.891$, $+0.073$, McNemar $p=9.7{\times}10^{-14}$; \locn $0.911$ vs.\ $0.801$, $+0.110$, Wilcoxon $p=8.8{\times}10^{-30}$, $168/16/16$) and locality dominance over \bone (\locn $0.911$ vs.\ $0.666$, $+0.244$, $p=2.6{\times}10^{-33}$, $191/7/2$) with efficacy $0.964$ versus $0.981$ for \bone. The same ordering holds at $n{=}50$ (\method $0.968/0.926$ vs.\ \bzero\ $0.892/0.886$ and \bone\ $0.976/0.774$; $+0.076$ \eff\ over \bzero, McNemar $p=6.6{\times}10^{-5}$; $+0.041$ \locn\ over \bzero, Wilcoxon $p=5.1{\times}10^{-5}$; $+0.152$ \locn\ over \bone, $p=4.4{\times}10^{-9}$). At $n{=}500$ locality holds at $0.873$ (vs.\ $0.836$ on Qwen3-8B); at $n{=}1000$ it reaches $0.847$ vs.\ $\bzero$'s $0.448$ and $\bone$'s $0.151$; the larger model also exceeds Qwen3-8B at $n{=}1000$ on both axes ($0.853/0.847$ vs.\ $0.806/0.830$). Scaling from $8$B to $14$B thus reduces the weak-fact fraction and widens the dual-axis margin over \bzero, consistent with the key-geometry diagnostic.

\paragraph{Key geometry governs the efficacy--locality tradeoff.}
The four-model comparison links shared-key efficacy with pre-edit key geometry. The mean worst-language firing $\Amin$ of the shared QP key, computable before editing, varies with the weak-fact fraction: $\Amin$ $0.786\!\rightarrow\!0.777\!\rightarrow\!0.698\!\rightarrow\!0.602$ (Qwen3-14B, Qwen2.5, Qwen3-8B, Mistral) yields $10/200\!\rightarrow\!11/200\!\rightarrow\!47/200\!\rightarrow\!151/200$ facts below $\tauweak$, alongside the shared key's efficacy across models. Mistral has the lowest mean $\Amin$ and the lowest SLEA efficacy among these models; SLEA attains higher locality than both controls in all four. Cross-lingual key cosine ($0.602$, $0.571$, $0.593$, $0.445$ for the same four models) is correlated with $\Amin$ but not its sole determinant: Qwen2.5-7B has lower cosine than Qwen3-8B yet higher $\Amin$ and fewer weak facts, because its per-language keys fire more uniformly despite lower pairwise alignment. These measurements make $\Amin$ a useful pre-edit diagnostic of shared-key behavior across the tested models.
Table~\ref{tab:crossmodel} summarizes the cross-model results.

\begin{table}[!htbp]
\centering
{\footnotesize
\setlength{\tabcolsep}{3pt}
\begin{tabular}{llcc@{\hspace{3pt}}cc@{\hspace{3pt}}cc}
\toprule
& & \multicolumn{2}{c}{$\bzero$} & \multicolumn{2}{c}{$\bone$} & \multicolumn{2}{c}{\Method}\\
\cmidrule(r{3pt}){3-4}\cmidrule(r{3pt}){5-6}\cmidrule{7-8}
Model & $n$ & \eff & \locn & \eff & \locn & \eff & \locn\\
\midrule
Qwen2.5-7B  & 200  & 0.909 & 0.711 & 0.982 & 0.506 & 0.962 & 0.874\\
            & 500  & 0.916 & 0.533 & 0.524 & 0.007 & 0.924 & 0.845\\
            & 1000 & 0.907 & 0.334 & 0.489 & 0.002 & 0.832 & 0.830\\
\midrule
Mistral-7B  & 200  & 0.796 & 0.515 & 0.887 & 0.230 & 0.675 & 0.852\\
            & 500  & 0.792 & 0.349 & 0.818 & 0.114 & 0.596 & 0.803\\
\midrule
Qwen3-14B   & 50   & 0.892 & 0.886 & 0.976 & 0.774 & 0.968 & 0.926\\
            & 200  & 0.891 & 0.801 & 0.981 & 0.666 & 0.964 & 0.911\\
            & 1000 & 0.913 & 0.448 & 0.662 & 0.151 & 0.853 & 0.847\\
\bottomrule
\end{tabular}}
\caption{Cross-model results with key-only controls (multilingual value fitting). \eff compares target-answer likelihoods;
\locn measures preservation of the greedy next-token output.
\Method has the highest locality in each reported model-scale setting.}
\label{tab:crossmodel}
\end{table}

\FloatBarrier

\subsection{Cross-Benchmark Generalization}
\label{app:crossbench}

These supplementary comparisons use the earlier key-only controls with multilingual fitted values. The 15-language BMIKE-53 experiment at $n=100$ below uses a different language set and fact batch from the 51-language $n=200$ experiment in the main text.

\paragraph{BMIKE-53.}
On BMIKE-53 \citep{nie2025bmike} (15 languages: $\langs$ plus es, pt, ru, ar, he, fa, hi, tr, vi, id; $n{=}100$), \method attains the highest mean efficacy ($0.965$, $+0.108$ over \bzero), exceeding \bzero in $14$ of $15$ languages and \bone in all $15$. Gains over \bzero include he $+0.30$, ar $+0.22$, and fa $+0.30$, while \bone obtains $0.597/0.089$ in efficacy/locality. Locality reaches $0.856$ against \bzero's $0.714$, so the structural advantage of the shared key transfers across benchmarks
and language sets. The QP key's max-min construction matters more as language
count grows: at $n{=}200$ on this $15$-language set, the QP key beats the
per-language mean key on efficacy by $+2.2$pp ($0.948$ vs.\ $0.927$, McNemar
$p{=}6.3{\times}10^{-9}$), with the largest gains on the weakest languages
(he $+0.14$, ar $+0.06$), while the mean key holds only a borderline,
locality difference ($+1.6$pp, Wilcoxon $p{=}0.066$); the $n{=}100$
split shows the same ordering. The routing variant reaches locality
$0.627$ here: in the harder 15-language key geometry $69\%$ of facts fall below $\tauweak$ and are written with fifteen keys, and their per-fact locality correlates with \bone's at $0.507$, consistent with the multi-key locality losses observed at larger edit scales.

\paragraph{MLaKE.}
On MLaKE \citep{wei2025mlake} (Wikipedia fact-chain QA, same $\langs$, $n{=}200$ of $765$ adaptable facts with held-out same-relation neighborhoods), \method exceeds \bzero in both metrics (\eff $0.982$ vs.\ $0.919$; \locn $0.881$ vs.\ $0.629$), while \bone obtains locality $0.353$ at efficacy $0.983$. For cross-lingual transfer, editing with the shared key gives worst-language (ja) QA accuracy of $0.765$, exceeding \emph{every} single-language key's worst language (best: en-source $0.630$), at the same $N$-pair budget.
Table~\ref{tab:crossbench} summarizes both benchmarks.

\begin{table}[!htbp]
\centering
{\footnotesize
\setlength{\tabcolsep}{3pt}
\begin{tabular}{lcc@{\hspace{3pt}}cc@{\hspace{3pt}}cc}
\toprule
& \multicolumn{2}{c}{$\bzero$} & \multicolumn{2}{c}{$\bone$} & \multicolumn{2}{c}{\Method}\\
\cmidrule(r{3pt}){2-3}\cmidrule(r{3pt}){4-5}\cmidrule{6-7}
Benchmark & \eff & \locn & \eff & \locn & \eff & \locn\\
\midrule
BMIKE-53 & 0.857 & 0.714 & 0.597 & 0.089 & 0.965 & 0.856\\
MLaKE    & 0.919 & 0.629 & 0.983 & 0.353 & 0.982 & 0.881\\
\bottomrule
\end{tabular}}
\caption{Cross-benchmark generalization with key-only controls (\eff: total answer log-likelihood comparison; \locn: greedy next-token agreement).
BMIKE-53: 15 languages, $n{=}100$; MLaKE: 5 languages, $n{=}200$.
\Method achieves the best locality on both benchmarks; on BMIKE-53 it
also leads on efficacy. $\bone$ has lower locality on both benchmarks.}
\label{tab:crossbench}
\end{table}

\FloatBarrier

\subsection{Additional Scaling Analyses}
\label{app:scaling}

\paragraph{Fresh-neighborhood controls.}
To evaluate locality on newly sampled neighbors, we re-ran the comparison on fresh neighbor prompts, removing exact-string duplicates of each fact--language pair's original neighborhood. At $n{=}200$, \method reaches $0.766$, compared with $0.607$ for \bone+protection ($+0.159$, Wilcoxon $p=4.5{\times}10^{-34}$, $196/3/1$); \bzero+protection reaches $0.779$. The advantage over \bone+protection persists at $n{=}500$ ($0.718$ vs.\ $0.445$; $+0.273$, Wilcoxon $p=1.8{\times}10^{-83}$, $498/1/1$) and $n{=}1000$ ($0.682$ vs.\ $0.291$; $+0.392$, Wilcoxon $p=3.2{\times}10^{-165}$, $999/0/1$).

\paragraph{Design-choice analyses.}
A rank-4 language-discriminant subspace carries $\approx$$2\%$ of shared-key energy. Projecting it out leaves the QP key's firing at $A=0.702$, the same as before projection. The shared-key firing score is unchanged under this rank-four projection. The next-token distributional comparison yields the same locality ordering: mean KL divergence between pre- and post-edit next-token distributions is $0.456$ for \method vs.\ $1.942$ for $\bzero$ and $3.728$ for $\bone$ ($10{,}000$ neighbor prompts at $n{=}200$).

\paragraph{Protection budget frontier.}
The protection set trades efficacy against locality through its size, in the tested budget sweep. At $n{=}200$, firing-ranked top-$k$ pinning moves \locn from $0.634$ ($4$ pins) to $0.794$ ($32$) against $0.865$ at the full $\approx$$100$, with \eff drifting oppositely ($0.982\!\rightarrow\!0.965$). 

At $n{=}1000$ the tradeoff sharpens (the key-only controls are in Table~\ref{tab:key-only-main}): the full set holds \locn $0.830$ at \eff $0.806$; $32$-pin variants selected greedily or by firing-plus-metric dedup recover \eff $0.930$--$0.932$ at \locn $0.705$--$0.712$ (the two selectors tie on \eff, $p=0.26$, and differ by $0.008$ \locn); and QP-fused $10$-pin protection reaches \eff $0.967$, significantly \emph{above} \bzero's $0.897$ (McNemar $p=2.4{\times}10^{-37}$), at \locn $0.542$, still far above \bzero's $0.325$ and \bone's $0.073$ (all frontier-vs-baseline locality gaps $p<10^{-159}$). At $n{=}1000$, reducing the protection budget raises efficacy while lowering locality: the slim operating points dominate \emph{both} key-only controls on both axes (e.g., greedy $32$-pin: $+0.033$ \eff and $+0.387$ \locn over \bzero), while the full set has the highest locality among the tested pin budgets.

Protection coverage also matters. At a fixed small budget, we fuse the highest-firing valid-token key from each corresponding neighbor prompt across languages using the max--min QP. At $n{=}200$, ten fused pins yield $0.982/0.983/0.734$ in efficacy/generalization/locality, with $+0.051$ locality over firing-ranked top-$8$ ($p=4.9{\times}10^{-23}$). Fused protection gains $\approx0.013$ locality per pin over the greedy frontier at both tested scales. At $n{=}1000$, every slim variant has $0.118$--$0.288$ lower locality than the full set. On BMIKE-53, where each fact has a single neighbor entity, one fused pin per fact reaches locality $0.637$; five pins reach $0.705$, and ten reach $0.714$, matching \bzero at approximately constant efficacy ($\approx0.975$). These results link protection budget to coverage of distinct neighbor-subject clusters. 

A complementary axis is the number of shared keys: partitioning per-language keys into two clusters and solving a QP per cluster ($2N$ pairs) yields \eff $0.976$ / \locn $0.822$ at $n{=}200$, a Pareto point between the single shared key and \bone\ that shows the budget--locality tradeoff is smooth in the key count.

\begin{table}[!htbp]
\centering
{\scriptsize
\setlength{\tabcolsep}{4.5pt}
\begin{tabular}{lc}
\toprule
Configuration & Locality\\
\midrule
\multicolumn{2}{l}{\emph{Split-neighborhood unpinned locality $\locho$}}\\
\Method, $n{=}50$              & 0.871\\
\Method, $n{=}200$             & 0.790\\
\Method, $n{=}500$             & 0.759\\
\Method, $n{=}1000$            & 0.731\\
\Method, Qwen3-14B, $n{=}200$  & 0.857\\
\midrule
\multicolumn{2}{l}{\emph{Separate same-fact per-fact locality ($n{=}200$)}}\\
\Method on strong facts ($n_f{=}153$) & 0.868\\
\Method on weak facts ($n_f{=}47$)    & 0.857\\
$\bone$ on same weak facts            & 0.712\\
\bottomrule
\end{tabular}}
\caption{Top: unpinned locality from the split-neighborhood protocol (the Qwen3-8B values match Table~\ref{tab:unpinned}); the Qwen3-14B value is from a separate model run. Bottom: per-fact locality in a separate routing diagnostic, grouped by pre-edit trigger strength $\Amin\lessgtr0.62$ on the same case ids.}
\label{tab:heldout}
\end{table}

\paragraph{Held-out locality.}
Table~\ref{tab:heldout} (top) shows locality on unpinned neighbor prompts: $\locho$ reaches $0.871$ at $n{=}50$, $0.790$ at $n{=}200$, $0.759$ at $n{=}500$, and $0.731$ at $n{=}1000$. In a separate $n{=}200$ half-protection diagnostic, locality on the full ten-prompt neighborhood is $0.818$, $+0.108$ over \bzero's full-neighborhood \locn (Wilcoxon $p=2.4{\times}10^{-27}$) and $+0.248$ over \bone's ($p=4.4{\times}10^{-34}$). The same-fact comparison (Table~\ref{tab:heldout}, bottom) shows that on identical case ids, one shared key preserves $0.857$--$0.868$ per-fact locality, while writing the same weak facts with per-language keys yields $0.712$ with protection.

\FloatBarrier

\subsection{Case-Based Routing}
\label{app:fallback}

A case-based routing variant uses pre-edit key geometry to select the write scheme: compute the shared key's worst-language trigger strength $\Amin$ (Eq.~\eqref{eq:combined} of the main text) before editing, write facts with $\Amin<\tauweak$ ($\tauweak=0.62$) using per-language keys (the $\bone$ scheme, with the same protection), and keep the shared key for the rest. This routes low-firing facts to per-language writes and retains the shared key for other facts.

On Qwen3-8B, $47/200$ facts are weak at $n{=}200$, and routing them narrows the efficacy gap to $\bone$. The same-fact comparison localizes the associated locality change: within the fallback run, the shared-key strong facts hold per-fact locality $0.771$, while the same weak facts reach $0.857$ when written with the shared key but drop to $0.712$ when written with per-language keys under the same protection (Table~\ref{tab:heldout}). For these weak facts, routing raises efficacy while reducing locality relative to the shared-key write. At $n{=}500$ the hybrid's efficacy is statistically tied with \method (McNemar $p=0.43$). At $n{=}1000$, both metrics fall as each routed fact contributes $|\langs|$ written pairs, increasing interference among edit keys. Sweeping $\tauweak$ moves along this trade-off: a higher threshold routes more facts (better per-fact efficacy, more multi-key interference), a lower one converges back to pure \method. Routing every fact ($\tauweak{=}2$, equivalent to $\bone$+protection) retains high efficacy ($0.953$ at $n{=}500$, $0.906$ at $n{=}1000$) but locality caps at $0.750$ ($n{=}200$) and degrades to $0.604$/$0.382$, far below \method's $0.836$/$0.830$ ($+0.232$ and $+0.448$). SLEA uses the shared-key construction without case-based routing.

Routing also varies across models (Appendix~\ref{app:crossmodel}). On Qwen2.5-7B only $11/200$ facts are weak, and routing them changes efficacy by $-0.001$ while costing $0.016$ locality ($p=4.2{\times}10^{-9}$); on Qwen3-14B only $10/200$ are weak. On Mistral-7B, $151/200$ facts are weak; routing obtains efficacy $0.792$ versus $0.796$ for \bzero (McNemar $p=0.84$) and locality $0.679$ ($+0.165$ over \bzero, $p=3.0{\times}10^{-34}$). Routing raises locality at comparable efficacy on Mistral but reduces both metrics in the $n{=}1000$ Qwen3 edit.

\subsection{Language Coverage of the Value Objective}
\label{app:valuesep}

The shared value $\vzstar=\vh_{\mathrm{en}}+\vdelta$ is optimized jointly on the mean loss over $\langs$ (Eq.~\eqref{eq:value} of the main text). We compare this with two alternatives at $n{=}200$: combining separately optimized per-language offsets using the QP weights $\tilde{c}_l$ from Eq.~\eqref{eq:qp}, and jointly optimizing the value with QP-weighted rather than uniform language losses. The per-language offsets partially cancel: $\|\sum_l\tilde{c}_l\vdelta_l\|{\approx}91$, compared with $\|\vdelta\|{\approx}188$ for the joint uniform solution. The combined construction has lower efficacy ($0.829$ vs.\ $0.965$) and higher locality ($0.923$ vs.\ $0.865$). The simple mean of the per-language optima also differs in direction from the joint optimum ($\cos=0.62$). These results favor joint optimization over the tested combination of separate solutions. Within joint optimization, QP weighting changes the offset direction substantially ($\cos=0.625$ relative to uniform weighting), while the measured $\eff/\gen/\locn$ remain close ($0.958/0.947/0.863$ vs.\ $0.965/0.957/0.865$). We therefore use uniform language weights. Table~\ref{tab:valuesep} summarizes these comparisons.

\begin{table}[!htbp]
\centering
{\footnotesize
\setlength{\tabcolsep}{4pt}
\begin{tabular}{lccc}
\toprule
Value construction & \eff & \gen & \locn\\
\midrule
Per-lang pieces, QP-combined & 0.829 & 0.806 & 0.923\\
Joint, QP weights (NLL+KL)   & 0.958 & 0.947 & 0.863\\
Joint, uniform (\Method)     & 0.965 & 0.957 & 0.865\\
\bottomrule
\end{tabular}}
\caption{Value construction at $n{=}200$ on Qwen3-8B-Base.
All variants use the same keys and protection settings.
Combining separately optimized per-language offsets gives a smaller
offset norm ($\|\sum_l\tilde{c}_l\vdelta_l\|{\approx}91$
vs.\ $\|\vdelta\|{\approx}188$) and lower efficacy than joint
optimization. The two tested weighting schemes for joint optimization
yield similar results in this setting.}
\label{tab:valuesep}
\end{table}

\FloatBarrier

\section{Implementation Details}
\label{app:implementation}
\paragraph{Data and evaluation.} Multi-CounterFact has reported back-translation BLEU scores of $50.6$--$69.1$. Each fact contributes 50 neighborhood prompts (ten per language). For a wrapped edit prompt $\vx$, efficacy is $\mathbf{1}[\log P(o^{\mathrm{new}}\mid\vx)>\log P(o^{\mathrm{true}}\mid\vx)]$; generalization uses the same criterion on paraphrases. The half-held-out protocol uses the first five neighbor prompts for protection and the remaining five for evaluation.

\paragraph{Optimization and protection.} The MEMIT implementation builds on EasyEdit \citep{wang2024easyedit}. The full selector contributes approximately 100 zero-residual pairs per fact in the five-language setting. The greedy variant selects 32 positions from the 128 highest-firing candidates using an $M$-cosine redundancy penalty. The fused variant takes the highest-firing valid-token key from each corresponding neighbor prompt across languages and combines them using Eq.~\eqref{eq:qp}. In the additional context-template runs at $n=200$, phase-A targets, second moments and neighborhood caches were reused.

\section{Additional Value-Side Diagnostics}
\label{app:sae-details}
For the SAE experiment in Section~\ref{sec:exp:sae}, the language-specificity statistics use 3,000 monolingual Wikipedia sentences per language, evaluated on the unedited model at the same hook point. The fitted offset satisfies $\|\vdelta\|=2.53\|\vh_{\mathrm{en}}\|$ on average; $\cos(\vdelta,\vzstar)=0.93$, compared with $\cos(\vh_{\mathrm{en}},\vzstar)=0.36$.

Among the top-200 features ranked by the absolute counterfactual activation difference, 40--50\% are shared across languages (cross-language Jaccard $0.37$--$0.50$). The absolute-difference ranking is negatively correlated with language specificity (Spearman $-0.57$ to $-0.77$). Under the shared-minus-language comparison, language-identity feature differences have $z$-scores relative to random feature sets of $-12.6$ (zh), $-20.9$ (de), $-7.1$ (ja), and $+11.1$ (en). These post-layer residual-stream measurements show a stronger English-identity signature in the shared-key output and stronger non-English identity at language-specific keys. The English-centered pattern is consistent with prior observations of English-aligned internal representations \citep{wendler2024llamas,schut2025think,nie2025confusion}.

\clearpage
\section{Sensitivity to the Second-Moment Weight}
\label{app:lambda}

At $n=1000$, a sensitivity experiment varies $\lambda$ in the key metric, protection selection, and final solve (Table~\ref{tab:lambda-sensitivity}). Efficacy rises from $0.689$ at $\lambda=7500$ to $0.865$ at $30000$, then decreases slightly at larger weights; locality stays between $0.811$ and $0.856$. This sweep uses a separate edit from the main comparison in Table~\ref{tab:main}.

\begin{table}[!htbp]
\centering
\small
\begin{tabular}{rccc}
\toprule
$\lambda$ & \eff & \gen & \locn\\
\midrule
7,500  & 0.689 & 0.652 & \textbf{0.856}\\
15,000 & 0.812 & 0.783 & 0.825\\
30,000 & \textbf{0.865} & \textbf{0.833} & 0.811\\
60,000 & 0.860 & 0.829 & 0.819\\
75,000 & 0.852 & 0.820 & 0.825\\
\bottomrule
\end{tabular}
\caption{$n=1000$ SLEA second-moment-weight experiment on Qwen3-8B-Base. Changing $\lambda$ changes the shared-key metric, protection selection, and final solve together. Bold denotes the highest value in each metric column.}
\label{tab:lambda-sensitivity}
\end{table}

\paragraph{Per-language-key sensitivity.}
This supplementary sweep uses the key-only \bone control of Appendix~\ref{app:key-only}, with multilingual fitted values.
At $n{=}1000$, increasing $\lambda$ for $\bone$ from $15000$ to
$60000$ and $75000$ raises efficacy from $0.634$ to $0.854$ and
$0.907$, while locality remains low ($0.073$, $0.194$, and $0.220$).
At $n{=}500$, $\lambda{\times}4$ gives $\bone$ efficacy $0.960$.

\end{document}